\documentclass{ocrreport}
\title{OCR Without Neural Nets}
\author{Xingsong Ye, Yanglin Huang, Pinxuan Chen, Yuanjie Chen, Zhixian Li, Jinzheng Li, Zhiheng Li, Chenyu Mu, Linnan Zhao, Haojie Zhang, Chenmin Yu, Weiyao Zhang, Yunyan Xiao, Conghan Yue, Shijie Li}
\byline{%
  \byname{Xingsong Ye}{1,*}{}\quad
  \byname{Yanglin Huang}{1,*}{ylhuang25@m.fudan.edu.cn}\quad
  \byname{Pinxuan Chen}{1,*}{pxchen25@m.fudan.edu.cn}\quad
  \byname{Yuanjie Chen}{1,*}{yuanjiechen26@m.fudan.edu.cn}\quad
  \byname{Zhixian Li}{1,*}{lizx25@m.fudan.edu.cn}\\[1pt]
  \byname{Jinzheng Li}{1,*}{lijz26@m.fudan.edu.cn}\quad
  \byname{Zhiheng Li}{2}{lizhiheng2025@ia.ac.cn}\quad
  \byname{Chenyu Mu}{3}{cym9131@gmail.com}\quad
  \byname{Linnan Zhao}{3}{zhaolinnan311@gmail.com}\quad
  \byname{Haojie Zhang}{4}{eehaojiezhang@gmail.com}\\[1pt]
  \byname{Chenmin Yu}{5}{ycm@mail.nankai.edu.cn}\quad
  \byname{Weiyao Zhang}{1}{zhangweiyao25@m.fudan.edu.cn}\quad
  \byname{Yunyan Xiao}{1}{yyxiao25@m.fudan.edu.cn}\quad
  \byname{Conghan Yue}{1,\dagger}{chyue25@m.fudan.edu.cn}\quad
  \byname{Shijie Li}{6,\dagger}{shijie.li@austin.utexas.edu}}
\affiliation{%
  \institute{1}{Fudan University}\qquad \institute{2}{Institute of Automation, Chinese Academy of Sciences}\\
  \institute{3}{Xidian University}\qquad \institute{4}{South China University of Technology}\\
  \institute{5}{Nankai University}\qquad \institute{6}{The University of Texas at Austin}}
\contacts{\href{mailto:chyue25@m.fudan.edu.cn}{chyue25@m.fudan.edu.cn}\qquad \href{mailto:shijie.li@austin.utexas.edu}{shijie.li@austin.utexas.edu}}
\reportlinks{\resourcelabel{Code}\ \href{https://github.com/YesianRohn/ocr-without-neural-nets}{github.com/YesianRohn/ocr-without-neural-nets}
\hfill\href{https://huggingface.co/spaces/Yesianrohn/ocr-without-neural-nets}{\resourcelabel{Live Demo}}\quad
\href{https://huggingface.co/datasets/Yesianrohn/OpenOCRv2-Eval}{\resourcelabel{Evaluation Data}}}
\reportabstract{Deep learning has transformed optical character recognition (OCR), yet much of the process by which a machine reads remains hidden inside a black box. OCR Without Neural Nets is an ambitious experiment in making the entire act of reading open to inspection. We return to classical image processing to explore how far we can take a simple visual intuition. The shapes of characters and the spaces between them provide clues to both what we are reading and where one character ends and the next begins. With fonts as its only training data, our reader outperforms Tesseract on 16 of 35 tasks across three public benchmarks, while Tesseract leads overall. The value of an explicit model extends beyond its accuracy. We can trace a transcription back to the image and test competing explanations for an error. We release the full implementation and a browser demo so that anyone can study how the system works and build on it.}
\begin{document}
\maketitle

\begin{center}
\includegraphics[width=\linewidth]{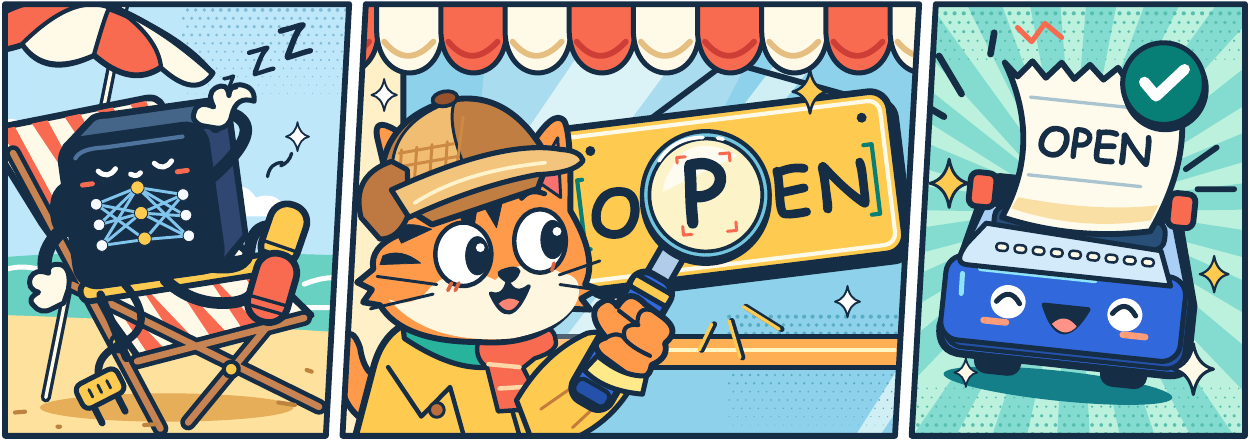}
\captionof{figure}{\captiontitle{The Neural Network Takes a Day Off.} While the network rests, a detective reads the sign by inspecting the shapes of the letters. Our reader uses the same visual clues.}
\label{fig:comic}
\end{center}

\clearpage
\section{Introduction}
In Figure~\ref{fig:comic}, a vertical stroke and a loop form the letter \texttt{P}. Adding a diagonal stroke below the loop turns it into an \texttt{R}. If the loop breaks, the reader must decide whether the two pieces still belong to the same letter. Decorative lettering makes such decisions especially difficult~\citep{ye2026waterec}. We set out to build an OCR system in which we can follow each such decision from the ink in the image to the final transcription. The system uses no neural networks, learns from rendered glyphs alone and reads without a lexicon, a language model or a list of common transcription errors.

\subsection{Motivation and Scope}
Classical OCR systems combined image processing, shape descriptors and statistical classifiers~\citep{mori1992historical,smith2007tesseract}. A central insight was that recognition can help determine where to split a line into characters~\citep{casey1996segmentation}. Neural sequence recognizers later learned to map images to strings without explicitly locating each character~\citep{shi2017crnn}. We revisit the earlier approach because the source of a reading error matters when other systems rely on it. In FlowTranslator, for instance, recognized text helps form the translation prompt~\citep{li2027flowtranslator}. A single misplaced character boundary can change the translation before the system edits the image.

Inspired by Weng's experiments with coding agents~\citep{weng2026beating}, we used Codex to help develop the reader. The program runs locally with NumPy, OpenCV and Pillow and makes no calls to a generative model. We compare it with Tesseract on public benchmarks, measure classification accuracy when character boundaries are known and test how often reconsidering those boundaries improves recognition on real images.

\section{From Pixels to Text Regions}
\label{sec:det}
\begin{center}
\includegraphics[width=\linewidth]{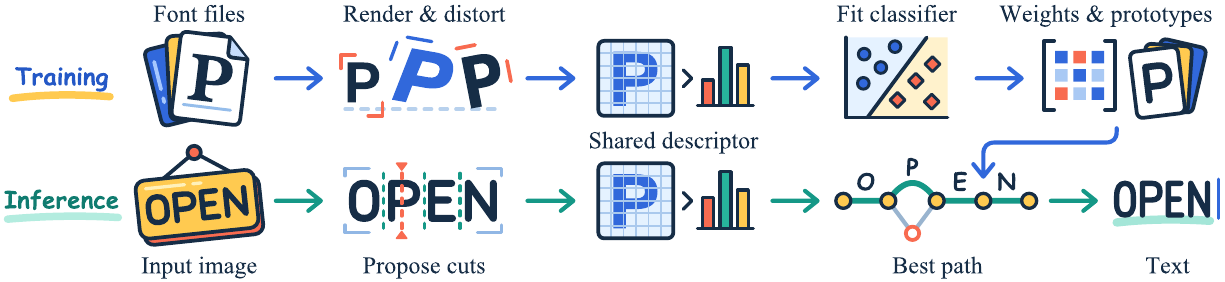}
\captionof{figure}{\captiontitle{Training and Inference.} The same descriptor represents rendered glyphs and candidate regions. In the lower row, the best path skips the proposed cut through the letter \texttt{P}. A supplied crop bypasses line detection.}
\label{fig:pipeline}
\end{center}

\lead{Regular Pages.} We convert the image to grayscale after applying its EXIF orientation. The page detector chooses a foreground polarity, applies a global threshold and removes long horizontal and vertical rules. It projects the remaining ink onto the vertical axis and groups neighboring rows. The page hypothesis needs at least three plausible text bands, a consistent range of heights and sufficient coverage of the foreground.

\lead{Scene Text.} If the page test fails, we search for both dark and bright text under local contrast thresholds. Connected components with compatible sizes and positions form line candidates. We suppress a lower-ranked box when its intersection with an earlier box exceeds 54\% of the smaller area. We retain at most 160 scene candidates and sort them by row and then by horizontal position. The output boxes are axis-aligned.

\lead{Script Choice and Reading Order.} ScriptMoE learns to route images to experts for different scripts~\citep{ye2027scriptmoe}. Our reader uses a language hint to select a character set when available. Otherwise, it tries the Han classifier on the beginnings of up to three large regions and selects a character bank for the image based on how often Chinese characters receive high similarity scores. For Chinese pages, a second pass can apply a small rotation to concentrate ink along rows. This procedure assumes horizontal text and does not resolve the reading order of multiple columns or vertical lines.

\clearpage
\section{Glyphs as Training Data}
\label{sec:glyph}
\subsection{Rendering and Augmentation}
Synthetic training data for scene text recognition often capture the appearance of entire words. UnionST varies fonts and layouts in a rendering engine~\citep{ye2026unionst}, while TextSSR synthesizes text regions through diffusion~\citep{ye2025textssr}. TextRIRO combines edited and original images to construct longer text samples~\citep{ye2026textriro}. We use a single glyph as the unit of supervision so that we can vary its appearance independently of the surrounding text. We render each character with Pillow, record its mask, size and baseline position, and vary the scale, aspect ratio, rotation, shear, blur and threshold. We also dilate the strokes in some renderings. No real images enter the fit.

We organize the resulting examples into three banks with overlapping character sets (Table~\ref{tab:banks}). The Han bank includes 6,763 GB2312 Chinese characters as well as Latin letters, digits and punctuation. The basic Latin bank covers English. When a language hint is available, the reader can also draw on the extension bank for selected accented or Cyrillic letters.

\begin{center}
\tabsetup
\captionof{table}{\captiontitle{Training Data and Stored Indexes.} A setting is one combination of font file and rendering size. Column four gives the number of examples per class at one setting, including the original rendering. File sizes use decimal megabytes.}
\label{tab:banks}
\begin{tabular*}{\linewidth}{@{\extracolsep{\fill}}lrrrrrr@{}}
\toprule
Bank & Classes & Settings & Per class per setting & Total examples & Features & MB\\
\midrule
Han & 6,878 & 9 & 2 & 123,804 & 656 & 49.74\\
Basic Latin & 78 & 44 & 20 & 68,640 & 388 & 2.47\\
Extension & 227 & 17 & 20 & 77,180 & 388 & 5.18\\
\bottomrule
\end{tabular*}
\end{center}

\subsection{Shape and Stroke Direction}
For a candidate glyph, we trim empty margins and center a rescaled binary mask in a square of side $5g$. The resize partially preserves the aspect ratio. We use $g=8$ for the Han bank and $g=6$ for both smaller banks. The finer grid gives nearby strokes in a complex character a better chance of falling in different cells.

We smooth a copy of the mask with a Gaussian kernel and compute horizontal and vertical Sobel derivatives. We project the derivatives onto the two coordinate axes and the two diagonals. Taking the positive and negative parts separately gives eight directional responses, related to the gradient histograms used in classical detection~\citep{dalal2005hog}. We average each response over a $g\times g$ grid and concatenate them into $e$. A second grid of $(g+4)\times(g+4)$ cells measures foreground density $d$ on the unsmoothed mask. With $u(v)=v/\max(\lVert v\rVert_2,10^{-7})$, the descriptor is
\begin{equation}
  \phi(m)=\big[\,0.88\,u(\sqrt e)\,,\thickspace 0.47497\,u(d)\,\big],
  \qquad \dim\phi=8g^2+(g+4)^2 .
  \label{eq:feature}
\end{equation}
The square root acts elementwise. Normalizing the two blocks separately preserves a contribution from ink density even when the gradient responses are strong.

\subsection{Fitting the Classifier}
Let $X$ contain one descriptor per row and let $Y$ contain the corresponding one-hot class labels. For a design matrix $Z$, we apply ridge regression~\citep{hoerl1970ridge} to these targets to fit a multiclass classifier. We solve
\begin{equation}
 (Z^{\mathsf T}Z+\lambda I)W=Z^{\mathsf T}Y,\qquad \lambda=1.4 .
 \label{eq:ridge}
\end{equation}
All three banks use $Z=X$. The right-hand side is a sum of rows grouped by class. This lets us compute it without materializing $Y$. We store prototypes as 8-bit vectors and linear weights in half precision. For the two smaller banks we also fit a second classifier on radial basis features $Z_{ij}=\exp(10(x_i^{\mathsf T}b_j-1))$, where $b_j$ is a normalized prototype from an unaugmented rendering. The Han bank omits this expansion. For this bank the coefficient matrix in Eq.~\eqref{eq:ridge} is $656\times656$, regardless of the number of training examples.

\clearpage
\section{Reading a Line}
\label{sec:decode}
\subsection{Building a Graph of Possible Characters}
The components of a Chinese character can themselves look like characters. IDSpect uses these components and their spatial relations to evaluate the quality of rendered Chinese text~\citep{xie2026idspect}. For recognition, the same structure makes a gap ambiguous. In Figure~\ref{fig:graph}, a blank column separates two parts of a single character. We keep both interpretations until the recognizer can compare the evidence for each one.

For Latin text, we estimate word boundaries from horizontal gaps and propose cuts at empty columns or narrow stroke connections. For Han text, we generally decode the whole line and split wide runs near minima of the vertical projection. Each proposed boundary is a vertex in a directed acyclic graph. An edge $(i,j)$ treats up to six consecutive fragments as one glyph. A merged span cannot exceed $1.44$ times the trimmed word or line height. For Han text, we allow gaps of up to $0.29$ times that height. Latin fragments must touch at the cut.

\begin{center}
\includegraphics[width=\linewidth]{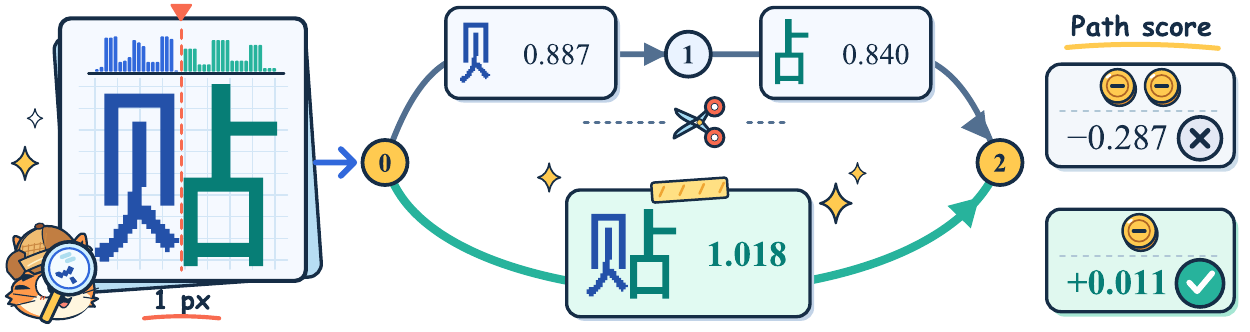}
\captionof{figure}{\captiontitle{One Glyph, Two Paths.} The bars count ink pixels in each column of ti\=e (to paste). The blank column suggests a cut. Each coin represents a cost of $1.007$ per character. After two deductions, the split path scores $-0.287$. Reading the glyph as a whole scores $+0.011$.}
\label{fig:graph}
\end{center}

\subsection{Scoring and Decoding}
For a Han candidate we retain the 12 highest linear scores. We compare the candidate descriptor with the nine stored font and size prototypes for each shortlisted class. The class score combines the maximum prototype similarity, a clipped linear score and a penalty for atypical glyph geometry. The small banks evaluate every enabled class and combine template similarity with both ridge predictions. Relative width, height and baseline position help distinguish symbols with similar ink patterns.

Let $s_{ij}(c)$ denote the resulting visual score for class $c$ on edge $(i,j)$ and let $p_{ij}$ penalize wide gaps or cuts through connected strokes. With $D(0)=0$, the best prefix score is
\begin{equation}
 D(j)=\max_{(i,j)}\left[D(i)+\max_{c}s_{ij}(c)-\tau-p_{ij}\right].
 \label{eq:dp}
\end{equation}
The per-character cost $\tau$ is 1.007 for the Han bank and 0.94 for the smaller banks. It controls the tendency to accumulate rewards by predicting many short spans. Backtracking gives the best boundaries under Eq.~\eqref{eq:dp}. For Latin words, we rerank labels at these fixed boundaries using font agreement, case and digit patterns, and a small penalty for punctuation.

\subsection{Revisiting Uncertain Masks}
When the foreground mask is uncertain, we compare alternative readings of the same image. For a supplied crop, we vary the thresholding method, foreground polarity and rotation correction. A weak match for a Latin word can trigger another attempt to separate touching characters. For a detected region, we can instead resample the grayscale patch and decode a sharper mask. We rank the resulting readings by visual similarity.

\clearpage
\section{Evaluation on Public OCR Benchmarks}
\label{sec:eval}
We evaluate the reader on 9,143 inputs across 35 tasks using the public OpenOCRv2-Eval protocol and its Tesseract results~\citep{ye2026openocrv2}. We fit the classifiers exclusively on synthetic glyphs. During development we inspected errors on these benchmarks and compared three versions of the reader, so the final scores reflect that selection.

\subsection{Inputs and Scoring}
\lead{ICDAR Series.} This suite combines ICDAR 2013, ICDAR 2015, SROIE, HierText and the Taiwan historical maps subset of MapText~\citep{karatzas2013icdar,karatzas2015icdar,huang2019sroie,long2022hiertext,long2023hiertext,maptext2025}. We use the evaluation package's common text spotting protocol. A prediction counts as correct if it matches a reference region one to one at intersection over union above 0.5 and passes the transcription check. The check ignores case and permits specified punctuation at reference boundaries. We use word boxes for ICDAR 2013, ICDAR 2015 and HierText, and line boxes for SROIE and MapText. We average the five dataset F-measures. This common scoring rule differs from some original competition protocols.

\lead{CC-OCR.} We evaluate the Multi-Scene OCR and Multilingual OCR tracks of CC-OCR~\citep{yang2025ccocr}, which comprise 13 and 10 subsets, respectively. The scorer pools matching units within each subset to compute micro F1. We average the 23 scores with equal weight, so a small handwriting subset contributes as much as a large scene subset.

\lead{OCRBench v2 Subset.} We select 2,000 examples from seven tasks in the public split of OCRBench v2~\citep{fu2025ocrbench}. We run recognition directly on 800 English crops. For 200 region questions we crop the image at the supplied coordinates before calling the page reader. The remaining tasks cover English and Chinese pages, spotting, grounding and counting. Grounding searches the output for the requested string. Counting uses the decoded text. We average the per-example scores, so the crop task accounts for 40\% of this benchmark.

\lead{Reference System.} The comparison uses Tesseract 5.3.4 with the LSTM engine and \href{https://github.com/tesseract-ocr/tessdata_best/tree/e12c65a915945e4c28e237a9b52bc4a8f39a0cec}{\texttt{tessdata\_best}}. It uses automatic segmentation for full pages (PSM 3), sparse text mode for scenes (PSM 11) and raw line mode for English crops (PSM 13). Both systems have access to language and task metadata. We include all tasks regardless of script coverage.

\begin{center}
\tabsetup
\captionof{table}{\captiontitle{Benchmark Comparison.} Scores range from 0 to 100. The mean gives equal weight to each benchmark. The last column counts tasks on which our system scores higher. Section~\ref{sec:nses} defines NSES, which measures how much reference text appears in the prediction.}
\label{tab:overall}
\begin{tabular*}{\linewidth}{@{\extracolsep{\fill}}lcc cc cc@{}}
\toprule
& &\multicolumn{2}{c}{Primary score}&\multicolumn{2}{c}{NSES}&\\
\cmidrule(lr){3-4}\cmidrule(lr){5-6}
Benchmark & Inputs & Ours & Tesseract & Ours & Tesseract & Wins\\
\midrule
ICDAR Series & 2,893 & \best{18.00} & 12.68 & 50.46 & \best{59.09} & 4/5\\
CC-OCR & 4,250 & 20.36 & \best{24.67} & 31.02 & \best{42.91} & 9/23\\
OCRBench v2 Subset & 2,000 & 23.53 & \best{33.15} & 44.17 & \best{57.73} & 3/7\\
\midrule
\textbf{Overall} & 9,143 & 20.63 & \best{23.50} & 41.88 & \best{53.24} & 16/35\\
\bottomrule
\end{tabular*}
\end{center}

\subsection{Performance Across Tasks}
Our largest lead over Tesseract is on ICDAR 2013, where we score 33.07 against 11.90. The difference reverses on English page OCR, with 37.04 against 65.88. Chinese page OCR favors our system by 16.02 points. The win count alone obscures the size of these differences. A lead of 0.11 points on MapText counts as one win, just as a lead of 21.17 on ICDAR 2013 does. Appendix~\ref{app:tasks} gives all 35 comparisons.

On CC-OCR, our system scores 41.92 on Chinese vertical text and 30.07 on Italian, compared with 26.01 and 28.02 for Tesseract. On Arabic it scores 15.55 against 54.22. The classifier cannot emit Arabic letters, so any credit must come from other content, such as numerals. Subset scores reflect both character coverage and recognition accuracy.
\clearpage
\section{Separating Classification from Segmentation}
\label{sec:experiments}
We study character classification and segmentation separately. Isolated glyphs give us exact character boundaries, allowing us to test how well a classifier trained on one set of fonts recognizes another. On photographs and scans of English text, we vary the boundaries available to the decoder while keeping the classifier fixed. The two experiments use different inputs, so the difference between their scores cannot be interpreted as a segmentation error rate.

\subsection{Character Classification on Unseen Fonts}
We render each of the 6,763 GB2312 Han characters once per font and size, using Noto Sans SC and Noto Serif SC at weight 400. Neither font file was used to fit the classifier. We use nominal sizes of 16 and 40 pixels, binarize and tightly trim each glyph, and pass it directly to the feature extractor. This gives 27,052 tests with known character boundaries. All 6,878 classes in the Han bank compete, including digits and punctuation. We do not update the model.

\begin{center}
\tabsetup
\captionof{table}{\captiontitle{Isolated Han Glyphs in Held-Out Fonts.} Each row covers 6,763 characters. Linear top-12 measures how often the true label reaches the shortlist. The final column gives top-1 accuracy after reranking.}
\label{tab:glyphs}
\begin{tabular*}{\linewidth}{@{\extracolsep{\fill}}lcccc@{}}
\toprule
Font & Size (px) & Linear top-1 & Linear top-12 & Reranked top-1\\
\midrule
Noto Sans SC & 16 & 91.23 & 99.81 & 95.22\\
Noto Serif SC & 16 & 89.41 & 99.67 & 93.27\\
Noto Sans SC & 40 & 96.53 & 100.00 & 99.11\\
Noto Serif SC & 40 & 96.39 & 100.00 & 98.96\\
\bottomrule
\end{tabular*}
\end{center}

At 16 pixels the true character is missing from the shortlist in only 13 cases for Noto Sans SC and 22 for Noto Serif SC. Most errors occur when the true class is available but loses to a different candidate. For Noto Serif SC at this size, reranking repairs 508 first choices and changes 247 correct predictions into errors. The net gain is 261 characters, or 3.86 percentage points. This experiment isolates the effect of rendering size. Real low-resolution recognition also involves blur, compression artifacts and variations in capture distance, as seen in the ICPR license plate competition~\citep{laroca2026lrlpr}.

\subsection{Ablations on 800 English Text Crops}
We change one component at a time and compare the predictions on each crop with those of the complete system. Rerunning the unmodified recognizer reproduces all 800 original predictions. We use the public crop scorer, which can give credit for a short reference contained in a longer prediction. Every observed score was either zero or one, so we can count how often each change helps or hurts.

\begin{center}
\tabsetup
\captionof{table}{\captiontitle{Paired Crop Ablations.} Lost and gained count examples that change from one to zero and from zero to one, respectively, relative to the complete system. Each variant starts from the same fitted banks.}
\label{tab:abl}
\begin{tabular*}{\linewidth}{@{\extracolsep{\fill}}lcccc@{}}
\toprule
Configuration & Credited & Lost & Gained & Score\\
\midrule
\textbf{Complete system} & 162 & 0 & 0 & 20.250\\
First valid mask only, no separation retry & 134 & 31 & 3 & 16.750\\
One elementary fragment per character & 97 & 73 & 8 & 12.125\\
No label reranking after path selection & 144 & 20 & 2 & 18.000\\
\bottomrule
\end{tabular*}
\end{center}

Restricting edges to $j=i+1$ in Eq.~\eqref{eq:dp} produces the largest drop in Table~\ref{tab:abl}. The decoder can still label each fragment, but it cannot undo an initial split. It loses credit on 73 crops and gains credit on eight, a net decrease of 8.125 percentage points. Each experiment starts from the complete system, so the three effects need not be additive.

\clearpage
\section{Error Analysis}
\subsection{Matching a Region and Reading Its Text}
We trace each reference region through the scorer's matching and transcription checks (Table~\ref{tab:pair}). Since the reader filters predictions after recognition, both stages affect the final match rate.

\begin{center}
\tabsetup
\captionof{table}{\captiontitle{Region Matching on the ICDAR Series.} Matched is the fraction of references with a matching box. Read is the fraction of those matches with a correct transcription.}
\label{tab:pair}
\begin{tabular*}{\linewidth}{@{\extracolsep{\fill}}lrrrrrr@{}}
\toprule
Dataset & References & Outputs & Matches & Correct & Matched (\%) & Read (\%)\\
\midrule
ICDAR 2013 & 1,095 & 1,191 & 563 & 378 & 51.42 & 67.14\\
ICDAR 2015 & 2,077 & 1,715 & 372 & 116 & 17.91 & 31.18\\
SROIE & 19,341 & 17,196 & 14,184 & 4,406 & 73.34 & 31.06\\
HierText & 167,188 & 78,646 & 56,621 & 32,667 & 33.87 & 57.69\\
MapText & 4,213 & 9,109 & 361 & 7 & 8.57 & 1.94\\
\midrule
\textbf{Pooled} & 193,914 & 107,857 & 72,101 & 37,574 & 37.18 & 52.11\\
\bottomrule
\end{tabular*}
\end{center}

The reader locates a larger share of regions on SROIE than on HierText (73.34\% versus 33.87\%), yet it reads a smaller share of the matched regions correctly (31.06\% versus 57.69\%). HierText accounts for most of the pooled matches and therefore has the greatest influence on the overall rates.

\subsection{Text Recovery Without Localization}
\label{sec:nses}
Normalized substring edit similarity (NSES)~\citep{ye2026openocrv2} measures how much of a target appears anywhere in the output. For a normalized nonempty target $t$ and prediction $p$,
\begin{equation}
 \operatorname{NSES}(t,p)=1-\frac{\min_{0\leq i\leq j\leq |p|}d_{\mathrm{edit}}(t,p[i:j])}{|t|}.
 \label{eq:nses}
\end{equation}
Here $d_{\mathrm{edit}}$ denotes Levenshtein distance. We take the best alternative per target, average over targets per image and then over eligible images, and multiply by 100. Targets are regions for ICDAR and whitespace-delimited fragments for CC-OCR. We exclude counting and grounding on OCRBench v2.

On SROIE, NSES gives our reader 79.83 points compared with 24.12 for spotting. It rewards partial matches and ignores extra text, such as the false detections above \texttt{RESTAURANT} in Figure~\ref{fig:mistakes}. Tesseract scores higher on NSES across all three benchmarks.

\begin{center}
\includegraphics[width=0.965\linewidth]{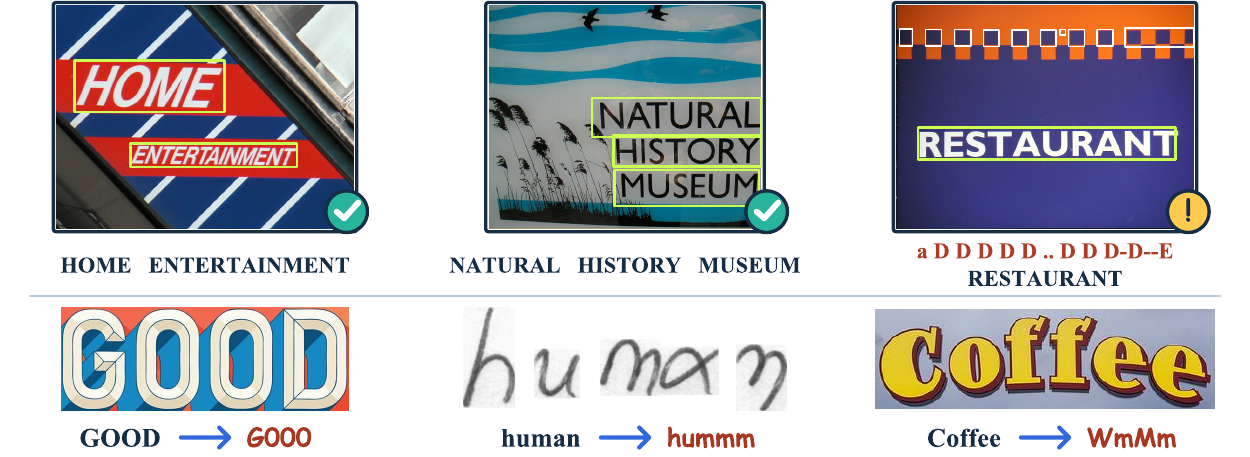}
\captionof{figure}{\captiontitle{Scene Text and Crop Recognition.} Above, detections and readings on ICDAR 2013~\citep{karatzas2013icdar}. Below, reference words and predictions on OCRBench v2~\citep{fu2025ocrbench}.}
\label{fig:mistakes}
\end{center}
\clearpage
\section{CPU Inference and Deployment}
\subsection{Timing Protocol}
We compare the native Python implementation with previously recorded Tesseract runs on the same Intel Xeon Gold 6326 server. Both systems had access to four physical cores and processed the same images in the same order, with ten warm-up calls and three timed passes per workload. Our implementation limits OpenCV and BLAS to one thread. The two sets of measurements were taken at different times, so thread use and machine load may differ.

We measure detection and recognition together on 340 images, taking ten from each of the 34 tasks other than English crop recognition. We time recognition separately on 100 English crops. In both workloads, timing starts with a decoded image after any cropping specified by the question. It includes grayscale conversion, OCR and construction of the native output. We exclude model loading, file access and formatting answers to benchmark questions.

\begin{center}
\tabsetup
\captionof{table}{\captiontitle{CPU Latency in Milliseconds per Input.} Percentiles use all three passes. Empty counts unique inputs without a text prediction. The two workloads use different images.}
\label{tab:time}
\begin{tabular*}{\linewidth}{@{\extracolsep{\fill}}llrrrr@{}}
\toprule
Workload & System & Mean & Median & 95th percentile & Empty\\
\midrule
Detection and recognition & Ours & 872.09 & 668.33 & 2,217.45 & 29/340\\
 & Tesseract & 893.98 & 416.64 & 3,157.84 & 12/340\\
\midrule
Crop recognition & Ours & 26.16 & 20.82 & 53.91 & 0/100\\
 & Tesseract & 17.27 & 10.99 & 56.73 & 0/100\\
\bottomrule
\end{tabular*}
\end{center}

Mean latency is close on the larger workload, but the distributions differ. Tesseract has a lower median and a longer upper tail. Comparing the mean time for each input over its three runs, our system is faster on 111 of 340 detection and recognition inputs and 15 of 100 crops. In a separate single-thread profile, classification accounts for 47.0\% of the detection and recognition time. The program computes an average of 1,742 candidate descriptors per image. Reducing redundant candidates is one concrete target for optimization.

\subsection{Reproducing the Implementation}
The reader comprises six Python modules with 797 lines in total, including training, inference, the command line interface, comments and blank lines. This count excludes the benchmark adapter, third-party libraries and browser interface. The fitted coefficients and templates occupy 57.39 MB across three files. The browser demo runs the same Python code in a Web Worker through Pyodide and loads the indexes on demand. The timings in Table~\ref{tab:time} apply only to native CPU execution.

\section{Limitations and Conclusion}
We set out to build an OCR system whose decisions we could trace back to the image. By returning to classical image processing and learning from fonts alone, we found that the shapes of characters and the spaces between them carry enough information to read text in a range of real scenes and documents. The limits of this approach become clear when the diversity of scripts, layouts and lettering styles exceeds what our visual assumptions can capture. The broader challenge is to build systems that can learn from this diversity while still allowing us to understand why they read an image as they do. We release our implementation so that others can examine those assumptions, challenge them and test new ideas about how machines read.

\clearpage
\bibliographystyle{abbrv}
\bibliography{references}

\clearpage
\appendix
\section{Complete Task Results}
\label{app:tasks}
\begin{center}
\tabsetup
\captionof{table}{\captiontitle{All 35 Tasks.} The higher score within each pair is in bold. A slash marks a task without a transcription target for NSES. Sample counts refer to the primary metric. NSES covers 2,889 ICDAR, 4,244 CC-OCR and 1,600 OCRBench v2 inputs.}
\label{tab:all}
\renewcommand{\arraystretch}{1.11}
\begin{tabular*}{\linewidth}{@{\extracolsep{\fill}}lrcccc@{}}
\toprule
& & \multicolumn{2}{c}{Primary score} & \multicolumn{2}{c}{NSES}\\
\cmidrule(lr){3-4}\cmidrule(lr){5-6}
Task & Inputs & Ours & Tesseract & Ours & Tesseract \\
\midrule
\rowcolor{PaleBlue}\multicolumn{6}{l}{\reportfamily\bfseries ICDAR Series (spotting F-measure)}\\
ICDAR 2013 & 233 & \textbf{33.07} & 11.90 & 54.04 & \textbf{55.35} \\
ICDAR 2015 & 500 & \textbf{6.12} & 2.52 & 25.84 & \textbf{40.97} \\
SROIE & 360 & \textbf{24.12} & 20.45 & 79.83 & \textbf{88.13} \\
HierText & 1,634 & 26.58 & \textbf{28.55} & 55.44 & \textbf{64.03} \\
MapText & 166 & \textbf{0.11} & 0.00 & 6.38 & \textbf{6.92} \\
\midrule
\rowcolor{PaleBlue}\multicolumn{6}{l}{\reportfamily\bfseries CC-OCR (micro F1)}\\
CORD & 100 & 40.60 & \textbf{42.91} & \textbf{74.95} & 46.64 \\
FUNSD & 50 & 35.35 & \textbf{60.49} & 82.31 & \textbf{89.50} \\
IAM & 50 & 2.29 & \textbf{20.91} & 38.88 & \textbf{68.27} \\
Chinese documents & 100 & 51.84 & \textbf{52.31} & \textbf{55.73} & 46.51 \\
Chinese handwriting & 50 & \textbf{10.01} & 6.73 & \textbf{8.70} & 6.08 \\
HierAgent & 100 & 34.80 & \textbf{38.38} & 65.15 & \textbf{65.97} \\
ICDAR 2015 & 500 & \textbf{6.69} & 4.43 & 26.00 & \textbf{40.12} \\
Inverse-Text & 500 & \textbf{5.28} & 2.14 & 12.69 & \textbf{29.87} \\
Total-Text & 300 & \textbf{13.75} & 7.42 & 28.30 & \textbf{42.12} \\
Chinese scene text & 450 & 3.47 & \textbf{8.84} & 5.48 & \textbf{11.18} \\
UGC LAION & 400 & 26.92 & \textbf{29.40} & 49.74 & \textbf{58.66} \\
Chinese dense text & 50 & 29.11 & \textbf{43.73} & 25.13 & \textbf{32.64} \\
Chinese vertical text & 100 & \textbf{41.92} & 26.01 & \textbf{23.33} & 17.48 \\
Arabic & 150 & 15.55 & \textbf{54.22} & 11.03 & \textbf{54.73} \\
French & 150 & \textbf{14.92} & 10.41 & 39.20 & \textbf{55.07} \\
German & 150 & \textbf{11.07} & 4.76 & 47.30 & \textbf{55.10} \\
Italian & 150 & \textbf{30.07} & 28.02 & 49.30 & \textbf{61.70} \\
Japanese & 150 & 15.09 & \textbf{37.01} & 13.61 & \textbf{30.23} \\
Korean & 150 & \textbf{18.93} & 18.70 & 10.79 & \textbf{30.06} \\
Portuguese & 150 & 16.32 & \textbf{18.28} & 44.39 & \textbf{66.98} \\
Russian & 150 & 12.35 & \textbf{12.90} & 43.45 & \textbf{52.35} \\
Spanish & 150 & 17.44 & \textbf{20.43} & 40.30 & \textbf{61.21} \\
Vietnamese & 150 & 14.54 & \textbf{18.92} & 47.16 & \textbf{57.93} \\
\midrule
\rowcolor{PaleBlue}\multicolumn{6}{l}{\reportfamily\bfseries OCRBench v2 Subset (task score)}\\
Region recognition (EN) & 200 & 24.88 & \textbf{50.40} & 57.42 & \textbf{71.99} \\
Full-page OCR (EN) & 200 & 37.04 & \textbf{65.88} & 76.18 & \textbf{83.28} \\
Text counting (EN) & 200 & 44.30 & \textbf{60.69} & / & / \\
Text grounding (EN) & 200 & \textbf{4.45} & 4.01 & / & / \\
Crop recognition (EN) & 800 & 20.25 & \textbf{31.13} & 37.62 & \textbf{56.86} \\
Text spotting (EN) & 200 & \textbf{5.32} & 3.76 & 17.94 & \textbf{26.15} \\
Full-page OCR (CN) & 200 & \textbf{38.30} & 22.28 & 51.32 & \textbf{52.98} \\
\bottomrule
\end{tabular*}
\end{center}
We use the public Tesseract record from the \href{https://huggingface.co/spaces/Yesianrohn/OpenOCRv2-Eval-Viewer}{OpenOCRv2 evaluation viewer}. The \href{https://github.com/YesianRohn/ocr-without-neural-nets/blob/main/results/comparison.csv}{comparison file} also reports earlier development results. We count a win whenever our primary score is higher, regardless of the margin.

\end{document}